\documentclass{mirod}

\newcommand{\reportassets}{figures/tech_report/}
\providecommand{\reportassets}{figures/}
\providecommand{\titlebreak}{ }
\newcommand{\papertitle}{MiroHand: A Unified Multimodal Model for\titlebreak Egocentric Hand Reconstruction}

\newcommand{\teaserblock}[1][0.85\linewidth]{%
  \centering
  \reportimage[#1]{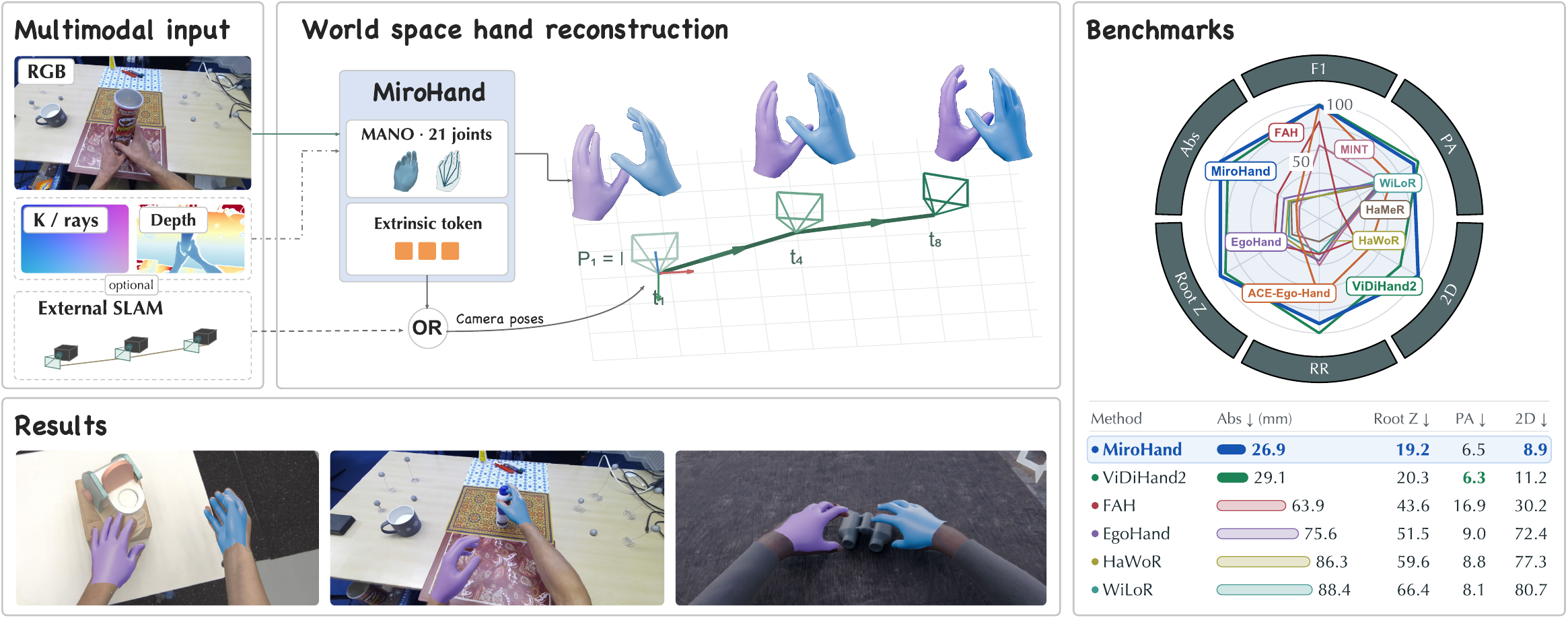}
  \captionof{figure}{MiroHand reconstructs metric 3D hands from multimodal
    egocentric video. The upper panels show the world-space reconstruction
    pipeline and benchmark comparisons. The bottom row shows reconstruction examples.}%
  \label{fig:tech-teaser}%
}

\newcommand{\reportimage}[2][\linewidth]{%
  \includegraphics[width=#1]{\reportassets#2.pdf}%
}

\renewcommand{\titlebreak}{\\}
\title{\papertitle}
\author[*]{Yifan~Wu}
\author[*]{Boran~Wang}
\author[*]{Zijing~Yang}
\author{Yuyang~Yang}
\author{Jianibieke~Adalibieke}
\author{Jiaxi~Jiang}
\author{Taku~Komura}
\author[\dagger]{Zhouyingcheng~Liao}
\author[\dagger]{Wenjia~Wang}

\affiliation{Miro Dynamics}
\affiliation{The University of Hong Kong}
\affiliation{ETH Zurich}

\contribution[*]{core contributor}
\contribution[\dagger]{project lead}

\logofile{\reportassets mirod-logo-stacked.png}
\afflogofile{\reportassets hku-logo.png}
\additionallogofile{\reportassets eth-zurich-logo.pdf}
\abstract{\begingroup
\providecommand{\method}{MiroHand}
To enable scalable embodied AI and human-centric learning, recent methods increasingly use 3D hands recovered from Internet videos and egocentric capture devices.
Since these sources span heterogeneous cameras and sensors, a unified model that can handle all of them is essential.
We present \method{}, a unified multimodal framework for world-space, metric-scale, egocentric hand reconstruction.
\method{} uses a Mixture-of-Transformers to jointly reason over RGB images, depth, camera intrinsics, and extrinsics, and predicts each hand in a ray-aligned virtual camera, handling diverse camera models under a single formulation.
This design enables a single framework to utilize different sensor information available in practical deployments.
Experiments show that we achieve state-of-the-art absolute metric accuracy on multiple benchmarks.

\smallskip
\begingroup
\normalfont\small\raggedright\urlstyle{same}
\noindent\makebox[3em][l]{\textbf{Code:}}\url{https://github.com/miro-dynamics/mirohand}\par
\noindent\makebox[3em][l]{\textbf{Blog:}}\url{https://mirod.ai/en/blog/mirohand-1-0}\par
\endgroup
\endgroup
}

\newcommand{\method}{MiroHand}
\providecommand{\eg}{\emph{e.g.}}
\providecommand{\mypara}[1]{\par\noindent\textbf{#1}\enspace\ignorespaces}
\hypersetup{
  pdftitle={\papertitle},
  pdfauthor={Yifan Wu, Boran Wang, Zijing Yang, Yuyang Yang, Jianibieke Adalibieke, Jiaxi Jiang, Taku Komura, Zhouyingcheng Liao, Wenjia Wang},
  pdfsubject={Technical report},
  pdflang={en-US},
}

\begin{document}
\clubpenalty=10000
\widowpenalty=10000
 \maketitle

\vspace{18pt}
\noindent\begin{minipage}{\linewidth}
  \captionsetup{skip=10pt}
  \teaserblock[\linewidth]
\end{minipage}

\clearpage
\section{Introduction}
Learning manipulation from human demonstrations offers a promising path toward scaling robot foundation models~\cite{zheng2026egoscale, li2026egowam}, where the accuracy of 3D hand reconstruction directly bounds what these models can learn.
Because video-based 3D hand recovery remains insufficiently accurate, many systems rely on motion-capture gloves~\cite{wang2024dexcap, tao2025dexwild, zhang2025doglove}, optical motion capture~\cite{zhan2024oakink2, li2025maniptrans}, or exoskeletons~\cite{fang2024airexo, fang2025airexo2, xu2025dexumi}, which hinder natural motion and are difficult to scale.
In contrast, egocentric capture devices~\cite{engel2023aria, kong2025ariagen2, hoque2025egodex, li2026egolive, punamiya2026egoverse, buildai2025egocentric100k} leave hands unencumbered and scale naturally, yet they are highly heterogeneous across sensors (\eg, RGB, depth, and IMU) and camera models (\eg, varying fields of view).
This calls for a hand reconstruction model that is both accurate and robust across diverse sensor configurations and camera models.

We present \method{}, a unified multimodal framework for crop-free, world-space, metric 3D hand reconstruction (Figure~\ref{fig:tech-teaser}).
Built on a Mixture-of-Transformers (MoT)~\cite{liang2024mot}, \method{} fuses RGB, depth, and camera intrinsics and extrinsics through modality-specific processing and joint attention to exploit signals from heterogeneous devices.
To handle diverse camera models under a single formulation, we unproject each hand's anchor keypoint into a camera ray and predict its orientation and range in a ray-aligned virtual camera, making predictions largely invariant to image location and lens type.
Unlike crop-based methods~\cite{pavlakos2024hamer, potamias2025wilor} whose external detectors struggle with overlapping hands, handedness confusion, and bystander hands in egocentric views, \method{} processes the full frame with dedicated left- and right-hand tokens to isolate the wearer's hands.
Finally, we lift per-frame reconstructions into a consistent metric world frame by refining an external camera trajectory with a lightweight residual adapter.

In summary, our contributions are:
\begin{itemize}
 \item \textbf{Unified multimodal reconstruction.} Our crop-free MoT architecture fuses full-frame RGB, camera geometry, and optional sensor depth to recover metric 3D egocentric hands across heterogeneous capture devices.
 \item \textbf{Ray-aligned camera and world-space formulation.} A ray-aligned virtual camera representation unifies pinhole and native fisheye lenses under a single decoding scheme, paired with a lightweight residual adapter for consistent metric world-space trajectories.
 \item \textbf{State-of-the-art accuracy and real-world utility.} \method{} achieves state-of-the-art absolute metric and world-space reconstruction across six benchmarks, validated with modality ablations and real-world dexterous robotic retargeting.
\end{itemize}

\section{Method}
Given eight egocentric frames, \method{} predicts MANO pose, shape, and
translation for both hands, together with image-space joints and
presence. A fixed MANO layer produces the joints and mesh vertices from
the predicted parameters. Figure~\ref{fig:report-method} illustrates the
overall architecture and world-space reconstruction pipeline.

\subsection{Multimodal Fusion and Training}
Full-frame RGB features provide a shared image memory for the left- and
right-hand queries. The ray encoder describes each region's viewing direction
and local angular footprint. The depth encoder lifts valid measurements into
3D before encoding them. Spatial Mixture-of-Transformers blocks apply
type-specific projections~\cite{liang2024mot} and allow the token types to
attend to one another. Temporal attention links corresponding hand queries
across the eight-frame clip. The \mbox{RGB+$K$} condition enables ray features
in the network. Geometric decoding can use calibration in every input
condition.

For the visual backbone, \method{} builds on the 5B Wan~2.2 video
model~\cite{wan2025wanopenadvancedlargescale} with a LoRA-adapted feature
extractor following ACE-Ego-Hand~\cite{liu2026aceegohand}. Using a video
backbone preserves fine-grained spatial detail---such as fingertip locations
and boundaries between adjacent fingers---while maintaining temporal coherence
across frames. We train the model on egocentric video with learned bimanual
queries, temporal context, hand presence supervision, and modality dropout so
a single model operates seamlessly across available sensor inputs.

\noindent\begin{minipage}{\linewidth}
  \centering
  \includegraphics[width=\linewidth]{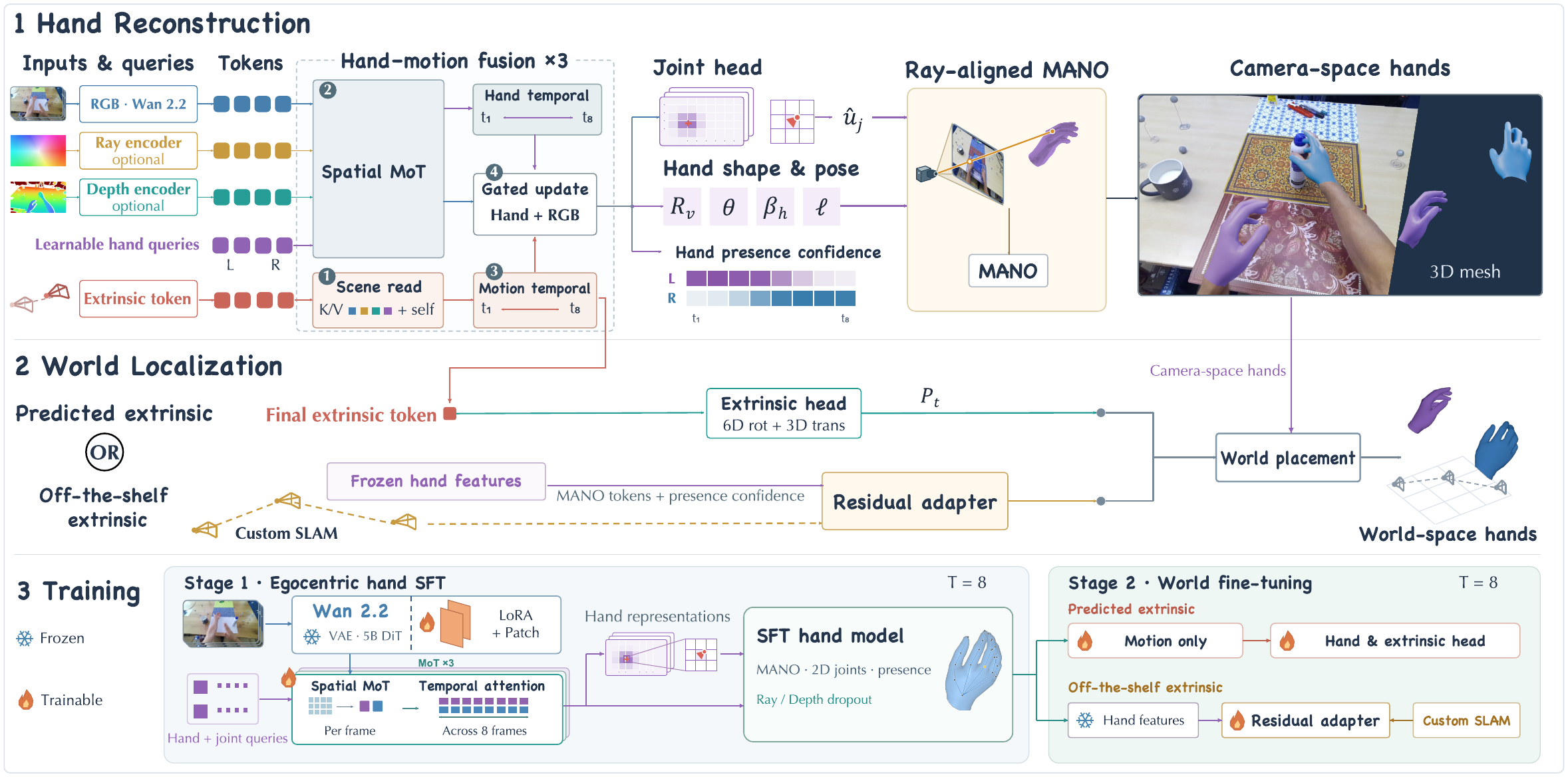}
  \captionof{figure}{\method{} architecture.
    Multimodal tokens drive camera-space MANO reconstruction, and world-space
    placement refines an external camera trajectory with a lightweight residual
    adapter.}
  \label{fig:report-method}
\end{minipage}

\subsection{Ray-Aligned Camera Representation}
\label{sec:report-ray}

Direct regression of a hand's camera-space XYZ position has to infer metric
distance from image cues such as apparent hand size. For a pinhole camera,
a hand of physical extent $S$ at depth $Z$ projects to approximately
$fS/Z$ pixels, where $f$ is the focal length in pixels. A longer focal length
can therefore make a distant hand appear as large as a nearer hand seen with a
shorter lens. Training across diverse fields of view can help the network learn
statistical cues to distance. Apparent size alone remains ambiguous when focal
length varies. Supplied intrinsics account for focal-length scaling explicitly.
The network estimates a normalized range from image evidence, and the decoder
recovers metric distance using the calibrated ray field.

\begin{figure}[tbp]
    \centering
    \reportimage[0.5\linewidth]{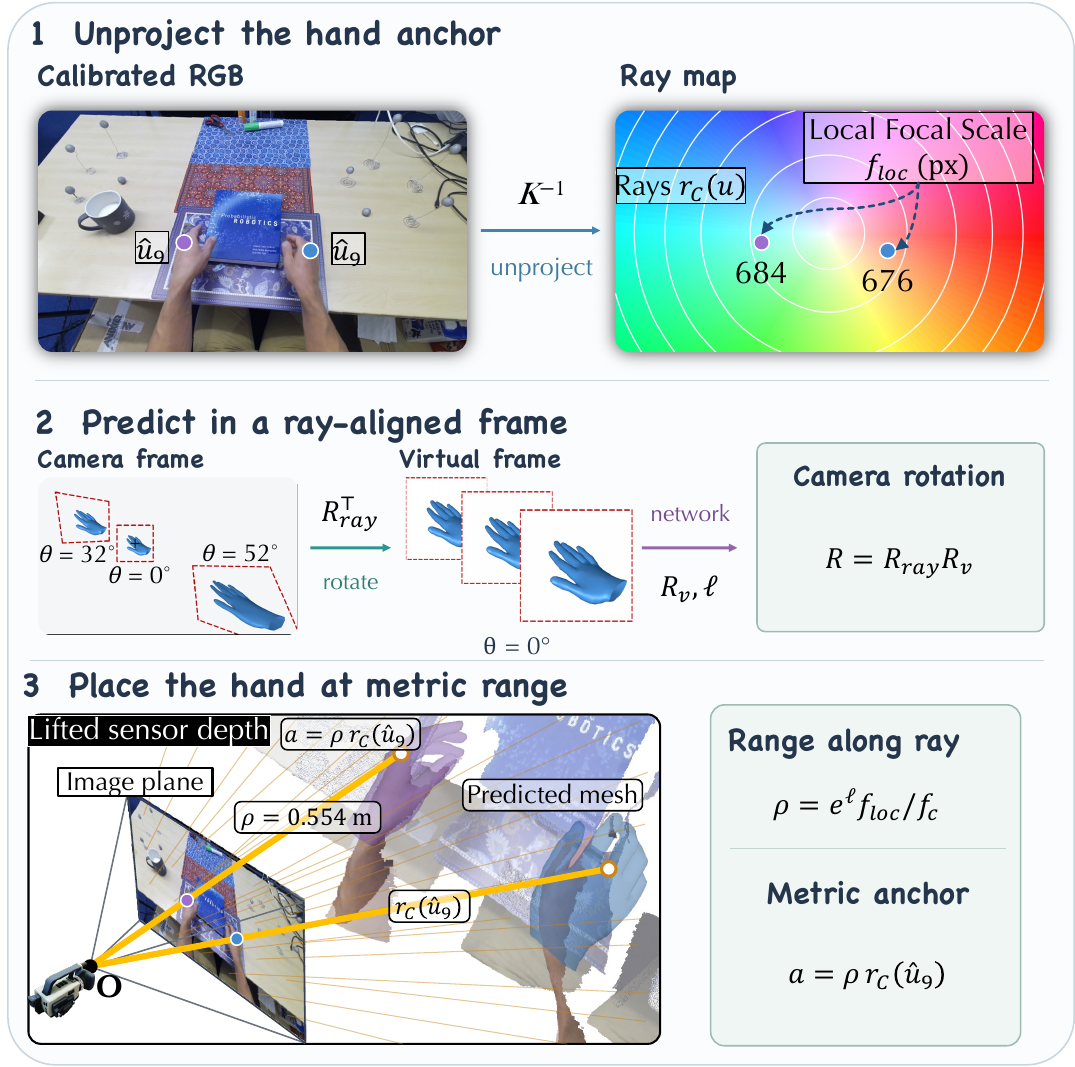}
    \caption{Ray-aligned MANO. We unproject the middle-finger
      MCP anchor, predict orientation in the ray-aligned frame, and recover the
      hand's metric position from range along the ray.}
    \label{fig:report-ray}
  \end{figure}

The hand queries localize the middle-finger MCP joint on a heatmap and
refine its pixel position with a 2D offset. The camera model unprojects
this pixel into a unit ray. The decoder aligns a virtual camera with the
ray and expresses the hand's root orientation in that frame.

The network predicts a normalized log-range. A focal scale computed from
local ray derivatives converts the prediction to meters. Multiplying the
recovered range by the unit ray yields the 3D MCP anchor. The MANO decoder
places the articulated hand at this anchor in the physical camera frame.

In wide-field cameras, off-axis magnification can change the apparent size
of a hand at fixed range. The calibrated pixel-to-ray Jacobian gives the
local solid angle per pixel, from which we derive an effective focal scale.
Aligning the virtual optical axis with the MCP ray expresses root orientation
relative to the viewing direction. Range normalization accounts for local
magnification, separating known projection effects from learned pose and
range cues. The same representation supports native fisheye RGB using
Fisheye624 calibration.

\subsection{World-Space Placement}

World-space placement maps the camera-space hand into the coordinate frame
of the first camera. When ground-truth camera poses are unavailable, an
external camera pose estimator such as $\pi^4$~\cite{wang2026pi4} or ViPE~\cite{huang2025vipe}
provides a coarse trajectory. Rotation and translation errors can persist
after metric scale correction and propagate to the hands' world-space
positions. A lightweight temporal residual adapter takes the estimated
trajectory and hand features and learns to predict a rigid residual for each
pose using ground-truth poses during training. This coarse-to-fine refinement
makes world-space placement more robust to errors in the external trajectory.
In addition, \method{} supports an optional internal camera-motion prediction
branch, where per-frame extrinsic tokens read multimodal features to directly
regress relative $SE(3)$ camera poses without an external SLAM pass.

\section{Experiments}
\subsection{Reconstruction Benchmarks}

\label{sec:report-camera-benchmark}

Table~\ref{tab:main} compares camera-space and world-space reconstruction
across six benchmarks: ARCTIC, H2O, HOT3D, SHOW3D, EgoDemo Pro, and
Gen-HumanEgo. For camera-space evaluation, \method{} uses a single unified
release checkpoint with calibrated RGB+$K$ inputs and standalone
sequence-level post-processing, which refines MANO pose, shape, and
translation over each sequence using \method{}'s own 2D keypoint predictions,
per-joint heatmap confidence, camera calibration, and optional registered
depth, without external 2D hand detectors or segmentation models.
For world-space evaluation, \method{} pairs camera-space predictions with
$\pi^4$~\cite{wang2026pi4} camera trajectories refined by the residual adapter following
Section~\ref{sec:report-world}. Abs, RR, and PA denote absolute,
wrist-relative, and Procrustes-aligned MPJPE, respectively, and Root Z measures
wrist depth error. The W and WA columns report world-space reconstruction
errors.

Across ARCTIC, HOT3D, SHOW3D, and EgoDemo Pro, \method{} achieves the best
absolute 3D accuracy (Abs) and wrist depth accuracy (Root Z), and sweeps all
five camera-space error metrics as well as Recall and F1 on SHOW3D while also
achieving the best wrist-relative accuracy (RR) and Recall on HOT3D. Across
all six benchmarks, \method{} delivers the lowest mean Abs (26.9\,mm), Root Z
(19.2\,mm), and 2D reprojection error (8.9\,px), while achieving second-best
Abs and 2D accuracy on both H2O and Gen-HumanEgo. In world-space
reconstruction, \method{} consistently achieves the lowest W and WA errors
across all six benchmarks, outperforming prior world-space methods by a clear
margin.

MiroHand supports pinhole and native fisheye inputs. On HOT3D, Aria
Fisheye624 calibration maps pixels in the original distorted RGB frames
directly to rays for camera conditioning and metric MANO placement.

\begin{table}[p]
\centering
\footnotesize
\setlength{\tabcolsep}{2.8pt}
\begin{tabular}{@{}llrrrrrrrrrr@{}}
\toprule
 & & \multicolumn{5}{c}{Camera space $\downarrow$} & \multicolumn{3}{c}{Presence (\%) $\uparrow$} & \multicolumn{2}{c}{World space $\downarrow$}\\
\cmidrule(lr){3-7}\cmidrule(lr){8-10}\cmidrule(l){11-12}
Dataset & Method & Abs & RR & PA & Root Z & 2D & Prec. & Recall & F1 & W & WA\\
\midrule
ARCTIC~\cite{fan2023arctic} & HaMeR~\cite{pavlakos2024hamer} & 85.89 & 30.49 & 9.70 & 78.21 & 66.48 & 99.87 & 94.06 & 96.87 & -- & --\\
  & WiLoR~\cite{potamias2025wilor} & 73.19 & 21.54 & \underline{7.15} & 62.99 & 64.24 & 99.87 & 94.06 & 96.87 & -- & --\\
  & HaWoR~\cite{zhang2025hawor} & 91.69 & 29.04 & 8.80 & 70.56 & 65.89 & 99.87 & 94.06 & 96.87 & \underline{91.68} & \underline{33.58}\\
  & MINT~\cite{zhu2026mint} & 123.63 & 31.55 & 9.62 & 107.58 & 74.95 & 99.06 & 95.43 & 97.21 & 163.34 & 54.30\\
  & EgoHand~\cite{chen2026egohand} & 92.67 & 20.50 & 8.97 & 82.84 & 48.74 & \underline{99.90} & 96.21 & 98.02 & -- & --\\
  & ACE-Ego-Hand~\cite{liu2026aceegohand} & 75.21 & \underline{13.98} & 7.48 & 69.71 & 17.40 & \textbf{99.98} & 98.87 & 99.42 & -- & --\\
  & FAH~\cite{cao2026fah} & 50.85 & 27.88 & 13.16 & 36.26 & 39.64 & 99.85 & 96.91 & 98.36 & 92.92 & 34.12\\
  & ViDiHand2~\cite{wang2026vidihand2} & \underline{32.95} & \textbf{13.70} & \textbf{6.89} & \underline{24.12} & \textbf{9.65} & 98.95 & \textbf{99.98} & \underline{99.46} & -- & --\\
  & \textbf{\method{}} & \textbf{29.54} & 18.17 & 7.77 & \textbf{19.63} & \underline{11.38} & 99.43 & \underline{99.87} & \textbf{99.65} & \textbf{57.55} & \textbf{22.04}\\
\midrule
H2O~\cite{kwon2021h2o} & HaMeR~\cite{pavlakos2024hamer} & 36.57 & 19.25 & 6.56 & 29.30 & 11.48 & \textbf{99.93} & 99.94 & 99.93 & -- & --\\
  & WiLoR~\cite{potamias2025wilor} & 31.03 & 17.41 & 5.67 & 23.10 & 11.02 & \textbf{99.93} & 99.94 & 99.93 & -- & --\\
  & HaWoR~\cite{zhang2025hawor} & 36.19 & 18.09 & 6.79 & 34.03 & 10.08 & \textbf{99.93} & 99.94 & 99.93 & 33.86 & 17.53\\
  & MINT~\cite{zhu2026mint} & 218.83 & 17.73 & 7.00 & 206.71 & 39.64 & 99.89 & \textbf{100.00} & 99.94 & 46.64 & 21.79\\
  & EgoHand~\cite{chen2026egohand} & 18.85 & 14.11 & 6.05 & 13.67 & 7.79 & 99.90 & 99.90 & 99.90 & -- & --\\
  & ACE-Ego-Hand~\cite{liu2026aceegohand} & 26.79 & 8.77 & 4.75 & 23.19 & 5.97 & \underline{99.92} & \textbf{100.00} & \textbf{99.96} & -- & --\\
  & FAH~\cite{cao2026fah} & 57.47 & 19.76 & 12.70 & 51.71 & 7.82 & 99.90 & \underline{99.99} & \underline{99.95} & \underline{20.27} & \underline{12.09}\\
  & ViDiHand2~\cite{wang2026vidihand2} & \textbf{11.02} & \textbf{7.42} & \textbf{4.08} & \textbf{8.86} & \textbf{4.20} & 99.90 & \textbf{100.00} & \underline{99.95} & -- & --\\
  & \textbf{\method{}} & \underline{14.63} & \underline{8.73} & \underline{4.66} & \underline{10.95} & \underline{5.19} & 99.90 & \textbf{100.00} & \underline{99.95} & \textbf{11.74} & \textbf{6.72}\\
\midrule
HOT3D~\cite{banerjee2025hot3d} & HaMeR~\cite{pavlakos2024hamer} & 122.15 & 73.20 & 11.27 & 68.19 & 101.38 & \underline{97.38} & 88.37 & 92.66 & -- & --\\
  & WiLoR~\cite{potamias2025wilor} & 112.90 & 40.55 & 8.89 & 59.60 & 108.45 & \underline{97.38} & 88.37 & 92.66 & -- & --\\
  & HaWoR~\cite{zhang2025hawor} & 129.80 & 33.07 & 8.57 & 82.38 & 93.57 & \underline{97.38} & 88.37 & 92.66 & \underline{100.56} & \underline{27.52}\\
  & MINT~\cite{zhu2026mint} & 84.43 & 26.95 & 8.85 & 44.49 & 50.03 & 96.63 & 95.62 & 96.12 & 159.39 & 50.23\\
  & EgoHand~\cite{chen2026egohand} & 103.91 & 43.34 & 10.20 & 56.19 & 90.98 & \underline{97.38} & 88.37 & 92.66 & -- & --\\
  & ACE-Ego-Hand~\cite{liu2026aceegohand} & 91.66 & 23.37 & 7.69 & 51.86 & 31.44 & \textbf{99.65} & 95.71 & \textbf{97.64} & -- & --\\
  & FAH~\cite{cao2026fah} & 75.11 & 44.24 & 17.84 & 38.23 & 24.63 & 96.64 & 98.20 & 97.41 & 107.61 & 28.75\\
  & ViDiHand2~\cite{wang2026vidihand2} & \underline{33.48} & \underline{13.68} & \textbf{5.66} & \underline{22.63} & \textbf{9.56} & 95.45 & \underline{99.86} & \underline{97.61} & -- & --\\
  & \textbf{\method{}} & \textbf{30.53} & \textbf{13.59} & \underline{6.09} & \textbf{19.27} & \underline{10.21} & 92.70 & \textbf{99.89} & 96.16 & \textbf{60.50} & \textbf{16.28}\\
\midrule
SHOW3D~\cite{rim2026show3dcapturingscenes3d} & HaMeR~\cite{pavlakos2024hamer} & 131.56 & 54.60 & 11.93 & 85.59 & 226.96 & \textbf{94.51} & 78.64 & 85.84 & -- & --\\
  & WiLoR~\cite{potamias2025wilor} & 128.11 & 52.75 & 11.53 & 84.84 & 226.83 & \textbf{94.51} & 78.64 & 85.84 & -- & --\\
  & HaWoR~\cite{zhang2025hawor} & 127.25 & 47.36 & 12.04 & 78.92 & 224.31 & \textbf{94.51} & 78.64 & 85.84 & 92.28 & 37.15\\
  & MINT~\cite{zhu2026mint} & 145.44 & 48.64 & 12.38 & 81.73 & 168.17 & \underline{94.50} & 86.75 & 90.46 & 101.54 & 43.33\\
  & EgoHand~\cite{chen2026egohand} & 120.86 & 45.18 & 11.45 & 76.33 & 221.38 & \textbf{94.51} & 78.64 & 85.84 & -- & --\\
  & ACE-Ego-Hand~\cite{liu2026aceegohand} & 116.52 & 24.60 & 10.28 & 100.67 & 41.81 & 93.73 & 96.82 & 95.25 & -- & --\\
  & FAH~\cite{cao2026fah} & 75.77 & 36.63 & 16.92 & 48.61 & 86.57 & 94.33 & 91.96 & 93.13 & \underline{81.53} & \underline{35.61}\\
  & ViDiHand2~\cite{wang2026vidihand2} & \underline{50.12} & \underline{22.94} & \underline{9.64} & \underline{30.12} & \underline{34.37} & 92.75 & \underline{97.92} & \underline{95.27} & -- & --\\
  & \textbf{\method{}} & \textbf{27.23} & \textbf{19.27} & \textbf{8.40} & \textbf{17.13} & \textbf{13.68} & 93.37 & \textbf{99.88} & \textbf{96.51} & \textbf{49.76} & \textbf{22.05}\\
\midrule
EgoDemo Pro~\cite{lightwheel2026egodemo} & HaMeR~\cite{pavlakos2024hamer} & 114.10 & 39.62 & 7.16 & 122.96 & 32.34 & \textbf{100.00} & 97.10 & 98.53 & -- & --\\
  & WiLoR~\cite{potamias2025wilor} & 106.70 & 31.76 & 6.90 & 105.36 & 33.50 & \textbf{100.00} & 97.10 & 98.53 & -- & --\\
  & HaWoR~\cite{zhang2025hawor} & 66.16 & 25.78 & 8.17 & 52.61 & 31.43 & \textbf{100.00} & 97.10 & 98.53 & 38.98 & 22.21\\
  & MINT~\cite{zhu2026mint} & 105.43 & 23.26 & 7.48 & 90.43 & 8.89 & \textbf{100.00} & \textbf{100.00} & \textbf{100.00} & 34.72 & 18.66\\
  & EgoHand~\cite{chen2026egohand} & 47.60 & 23.29 & 7.87 & 45.27 & 29.48 & \textbf{100.00} & 97.10 & 98.53 & -- & --\\
  & ACE-Ego-Hand~\cite{liu2026aceegohand} & 148.98 & 22.42 & 8.91 & 126.60 & 8.23 & \textbf{100.00} & \underline{99.97} & \underline{99.98} & -- & --\\
  & FAH~\cite{cao2026fah} & 47.45 & 39.11 & 22.12 & 35.21 & 8.41 & \textbf{100.00} & 99.85 & 99.92 & \underline{30.49} & \underline{16.62}\\
  & ViDiHand2~\cite{wang2026vidihand2} & \underline{13.62} & \textbf{7.12} & \textbf{4.40} & \underline{11.17} & \textbf{2.54} & \textbf{100.00} & \textbf{100.00} & \textbf{100.00} & -- & --\\
  & \textbf{\method{}} & \textbf{12.00} & \underline{7.14} & \underline{4.53} & \textbf{9.89} & \underline{2.70} & \textbf{100.00} & \textbf{100.00} & \textbf{100.00} & \textbf{19.61} & \textbf{10.42}\\
\midrule
Gen-HumanEgo~\cite{genrobot2026genhumanego} & HaMeR~\cite{pavlakos2024hamer} & 79.48 & 47.77 & 8.89 & 63.45 & 39.80 & \textbf{100.00} & 95.97 & 97.94 & -- & --\\
  & WiLoR~\cite{potamias2025wilor} & 78.35 & 44.17 & 8.50 & 62.23 & 40.08 & \textbf{100.00} & 95.97 & 97.94 & -- & --\\
  & HaWoR~\cite{zhang2025hawor} & 66.45 & 29.56 & 8.50 & 38.88 & 38.52 & \textbf{100.00} & 95.97 & 97.94 & 60.02 & 30.35\\
  & MINT~\cite{zhu2026mint} & 126.28 & 21.50 & \underline{7.27} & 109.10 & 25.94 & \textbf{100.00} & 98.75 & 99.37 & 56.78 & 26.71\\
  & EgoHand~\cite{chen2026egohand} & 69.47 & 35.51 & 9.22 & \underline{34.99} & 35.84 & \textbf{100.00} & 95.97 & 97.94 & -- & --\\
  & ACE-Ego-Hand~\cite{liu2026aceegohand} & 236.35 & \underline{21.09} & 8.15 & 203.08 & 12.96 & \textbf{100.00} & \underline{99.80} & \underline{99.90} & -- & --\\
  & FAH~\cite{cao2026fah} & 76.99 & 36.80 & 18.78 & 51.62 & 13.93 & \textbf{100.00} & 99.27 & 99.63 & \underline{43.15} & \underline{21.96}\\
  & ViDiHand2~\cite{wang2026vidihand2} & \textbf{33.68} & \textbf{18.95} & \textbf{6.90} & \textbf{24.98} & \textbf{6.73} & \textbf{100.00} & \textbf{99.85} & \textbf{99.92} & -- & --\\
  & \textbf{\method{}} & \underline{47.62} & 23.28 & 7.51 & 38.57 & \underline{10.51} & \textbf{100.00} & 99.36 & 99.68 & \textbf{42.74} & \textbf{21.67}\\
\bottomrule
\end{tabular}
\caption{Camera- and world-space reconstruction benchmarks. Camera-space results
  for \method{} use a single unified release checkpoint with standalone
  post-processing; world-space results follow Section~\ref{sec:report-world}.
  Errors are in mm, except 2D (px). For each dataset and metric, the best and
  second-best distinct values are bold and underlined, respectively.}
\label{tab:main}
\end{table}

\subsection{Camera Representation}
We compare direct camera-space XYZ regression against our ray-aligned
representation under matched training data, optimization schedule, and RGB
conditioning with supplied calibration for geometric decoding, evaluating raw
feed-forward predictions without post-processing.

\begin{table}[htb]
\centering
\captionsetup{skip=4pt}
\small
\setlength{\tabcolsep}{3pt}
\begin{tabular*}{0.52\linewidth}{@{\extracolsep{\fill}}lrr@{}}
\toprule
Dataset & Camera XYZ & Ray-aligned \\
\midrule
H2O & 38.61 & \textbf{20.85} \\
ARCTIC & 34.19 & \textbf{33.54} \\
\bottomrule
\end{tabular*}
\caption{Absolute MPJPE (mm) under RGB conditioning.}
\label{tab:report-representation}
\end{table}

As shown in Table~\ref{tab:report-representation}, the ray-aligned
representation consistently reduces absolute MPJPE on both evaluation sets,
lowering Abs-MPJPE from 38.61 to 20.85\,mm on H2O and from 34.19 to 33.54\,mm
on ARCTIC.
This gain is consistent with resolving the focal-length and distance ambiguity
discussed in

\mbox{Section~\ref{sec:report-ray}},

improving metric hand placement across diverse camera geometries.

\subsection{Input Modalities Ablation}

All conditions use the same calibration for geometric decoding and evaluate
raw feed-forward predictions without post-processing. As shown in
Table~\ref{tab:report-modalities}, incorporating camera intrinsics ($K$) and
sensor depth consistently improves reconstruction accuracy on the official H2O
test set. Compared to RGB+$K$, adding measured depth reduces errors across
every metric: Abs-MPJPE improves from 18.82 to 18.63\,mm, wrist-relative
MPJPE (RR) drops from 13.22 to 12.44\,mm, PA-MPJPE improves from 5.89 to
5.57\,mm, and 2D reprojection error decreases from 7.14 to 6.86\,px. These
results confirm that \method{} effectively leverages additional geometric and
depth cues whenever they are available at deployment time.

\begin{table}[htb]
\centering
\captionsetup{skip=4pt}
\small
\setlength{\tabcolsep}{3pt}
\begin{tabular}{@{}lrrrr@{}}
\toprule
Inputs & Abs $\downarrow$ & RR $\downarrow$ & PA $\downarrow$ & 2D $\downarrow$\\
\midrule
RGB & 18.66 & 13.38 & 5.92 & 7.24\\
RGB+K & 18.82 & 13.22 & 5.89 & 7.14\\
RGB+K+Depth & 18.63 & 12.44 & 5.57 & 6.86\\
\bottomrule
\end{tabular}

\caption{Input modalities on the official H2O test set.
  Abs, RR, and PA-MPJPE are in mm. The 2D error is in pixels.}
\label{tab:report-modalities}
\end{table}

\subsection{World-Space Reconstruction}

\label{sec:report-world}

For the world-space results in Table~\ref{tab:main},
\method{} combines calibrated RGB+$K$ reconstruction with $\pi^4$~\cite{wang2026pi4} camera
trajectories refined by our lightweight residual adapter, while baselines
follow their official world-space pipelines.

We report W and WA over 100-frame segments via alignment on the initial two
frames and the full segment, respectively, scored across all valid
ground-truth frames with a unified penalty for missed hands.

\subsection{Robotic Retargeting}
To illustrate the downstream utility of \method{}, we retarget its reconstructed
hand motions to a dexterous robotic hand mounted on a robotic arm.
The arm remains stationary and serves solely as a support, keeping the wrist
pose fixed while only the fingers move.

Figure~\ref{fig:report-robot} shows real-world retargeting demonstrations across
three manipulation tasks. These demonstrations provide qualitative evidence that
\method{} captures task-relevant finger articulation that can be transferred to
a robotic hand, supporting its use as a source of motion references for
dexterous manipulation.

\vspace{6pt}

  \par\noindent\begin{minipage}{\linewidth}
    \centering
    \includegraphics[width=\linewidth,height=0.45\textheight,keepaspectratio]{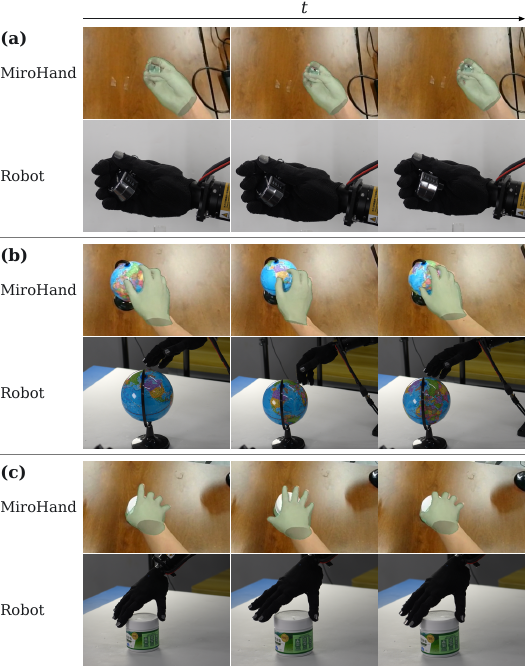}
    \captionof{figure}{Real-world retargeting from MiroHand reconstructions
      (top) to a dexterous robotic hand (bottom) across three manipulation tasks.
      The robot arm and wrist remain fixed.}
    \label{fig:report-robot}
  \end{minipage}\par

\section{Related Work}
\mypara{Camera-space hand reconstruction.} Most methods regress MANO~\cite{romero2017mano} parameters from detected RGB crops~\cite{pavlakos2024hamer,potamias2025wilor}, discarding scene context and hand location in the field of view.
Camera-aware variants condition crops on intrinsics or ray encodings for metric translation~\cite{prakash2024wildhands,valassakis2024handdgp,chen2026egohand}, while detector-free video models regress both hands directly from full frames~\cite{wang2026vidihand,liu2026aceegohand} or fit meshes to predicted 2D/3D joints~\cite{cao2026fah}.
\method{} unifies full-frame RGB, camera rays, and optional measured depth in a single MoT~\cite{liang2024mot} with a ray-aligned virtual camera for metric MANO decoding, leveraging complementary depth cues whenever available.

\mypara{World-space hand reconstruction.} World-space reconstruction additionally requires camera trajectories, which camera-space models offload to external SLAM~\cite{pavlakos2024hamer,potamias2025wilor,wang2026vidihand,liu2026aceegohand,chen2026egohand}.
SLAM-based pipelines pair hand estimation with a separate camera stage~\cite{yu2025dynhamr}: HaWoR~\cite{zhang2025hawor} combines hand-masked DROID-SLAM~\cite{teed2021droid} with Metric3D scale~\cite{yin2023metric3d} and motion infilling, while FAH~\cite{cao2026fah} uses a causal camera model online or hand-masked DROID-SLAM offline.
Feed-forward models bypass SLAM by regressing trajectories in a common frame~\cite{ye2026haptic} or jointly predicting hands and camera poses~\cite{zhu2026mint,suzuki2026dewhand}.
\method{} builds on external camera trajectories with a hand-conditioned residual adapter that refines camera poses using reconstructed hand features.

\mypara{Egocentric human data for robotics.} Human demonstrations provide scalable supervision for robot manipulation, either by pretraining or co-training policies on large-scale egocentric video~\cite{luo2025beingh0,luo2026beingh05,zheng2026egoscale,kareer2025egomimic,li2026egowam}, or by converting human motion into robot demonstrations via kinematic retargeting~\cite{qin2022dexmv,qin2023anyteleop} and tracking controllers~\cite{li2025maniptrans,xu2025dexplore}.
Both rely on metric wrist trajectories and finger articulation bounded by upstream video hand reconstruction, which MiroHand directly targets.

\section{Conclusion and Limitations}

We presented \method{}, a unified multimodal framework for crop-free,
world-space, metric 3D egocentric hand reconstruction. Built on a LoRA-adapted
Wan~2.2 video backbone and a Mixture-of-Transformers architecture, \method{}
fuses full-frame RGB, camera intrinsics, and optional sensor depth, and
decodes articulated MANO hands in a ray-aligned virtual camera that supports
both pinhole and native fisheye lenses. Combined with $\pi^4$ camera
trajectories refined by a lightweight residual adapter, \method{} achieves
state-of-the-art world-space accuracy across six benchmarks, strong metric
camera-space accuracy on public datasets, consistent gains from multimodal
sensor inputs, and transferable finger articulation in real-world robotic
retargeting.

Several limitations remain for future work. First, world-space reconstruction
accuracy still depends on the quality of the external camera trajectory
estimator; rapid head motion, severe motion blur, or low-texture environments
can introduce trajectory drift that is only partially corrected by the
residual adapter. Second, heavy hand-object or inter-hand occlusion can still
degrade fine finger articulation and hand presence precision. Finally, \method{} currently focuses on bimanual hand reconstruction from
RGB, camera calibration, and depth; extending the unified framework to
whole-body human motion and additional sensor modalities (such as IMU or
other egocentric signals) is an important direction for future work.

\clearpage
\begingroup
\footnotesize
\apptocmd{\thebibliography}{\setlength{\itemsep}{0pt}\setlength{\parsep}{0pt}}{}{}
\bibliographystyle{ieeetr}
\bibliography{references}
\endgroup

\end{document}